\documentclass[conference]{IEEEtran}

\usepackage{amsmath,amssymb,amsthm}
\usepackage{graphicx}
\usepackage{hyperref}
\hypersetup{hypertexnames=false}
\usepackage{booktabs}
\usepackage{algorithmic}  
\usepackage[numbers,sort&compress]{natbib}
\usepackage{xcolor}
\usepackage{colortbl}
\usepackage{multirow}
\usepackage{tikz}
\usepackage{todonotes}
\usepackage{placeins}

\usepackage{lipsum}
\usepackage{amsmath}
\usepackage{amssymb}

\usepackage{microtype}

\usetikzlibrary{calc,positioning,arrows.meta,shapes.geometric}

\newcommand{\dV}{\Delta V}
\newcommand{\method}{CoVa}

\begin{document}

\title{Counterfactual Value-Guided Adversarial Training in Self-Play for Robust Autonomous Driving}

\newif\ifredacted

\ifredacted
    \author{Redacted for review}
\else
    \author{
        Daniel Jost\textsuperscript{1},
        Luca Paparusso\textsuperscript{2},
        Jörg Wagner\textsuperscript{2},
        Anna Rothenhäusler\textsuperscript{1},
        Raghu Rajan\textsuperscript{1},
        Joschka Bödecker\textsuperscript{1}
    }
\fi

\maketitle

\thispagestyle{empty}
\pagestyle{empty}

\ifredacted
\else
    \begingroup
    \renewcommand\thefootnote{\textsuperscript{\arabic{footnote}}}
    \footnotetext[1]{Department of Computer Science, University of Freiburg, Germany. \texttt{jostd@informatik.uni-freiburg.de}}
    \footnotetext[2]{Bosch Center for Artificial Intelligence, Renningen, Germany. \texttt{\{luca.paparusso, joerg.wagner3\}@de.bosch.com}
    \begin{tikzpicture}[remember picture, overlay]
  \node[anchor=south, yshift=0.5cm] at (current page.south) {%
    \parbox{0.95\textwidth}{\centering\scriptsize\color{gray}%
      This work has been submitted to the IEEE for possible publication.
      Copyright may be transferred without notice, after which this version may no longer be accessible.}%
  };
\end{tikzpicture}}
    \endgroup
\fi

\begin{abstract}
Driving policies trained in self-play can converge to behaviors that rely on overly cooperative patterns, causing them to fail in real-world testing, where surrounding agents are not controllable and move differently.
We show that this effect is even more accentuated under comfort-constrained dynamics, as it rules out infeasible short-term evasive maneuvers.
Adversarial training offers a direct mitigation, but rewarding an opponent for the protagonist's failures encourages overly aggressive behaviors, such as trivial crashing, which makes the protagonist overly conservative.
We introduce Counterfactual Value-Guided Adversarial Training (\method{}), which rewards a co-trained driving adversary for the attributed drop in the protagonist's predicted return, while penalizing the adversary for actual collisions.
We obtain an attributable learning signal by masking only the adversary from the protagonist's observation and comparing the critic's predictions with and without it.
The resulting \emph{counterfactual value guidance} is dense, pair-specific, and requires neither a differentiable simulator nor a privileged expert.
An exploration reward additionally drives the adversary to force the protagonist into novel states with inaccurate value estimates. This expands the set of challenging scenarios, ensuring the adversary discovers a wide diversity of protagonist weaknesses.
On held-out high-interaction WOMD scenes, \method{} cuts the at-fault collision rate of a comfort-constrained policy under IDM traffic from $34.5\%$ to $9.5\%$ while improving goal reaching, and it transfers to non-reactive log replay, unseen learned behaviors, and the interPlan long-tail benchmark.
It also improves policies with unconstrained classic dynamics.

\end{abstract}

\section{Introduction}
\label{sec:introduction}

Large-scale self-play has emerged as a promising approach to training autonomous-driving policies: high-throughput simulators such as GigaFlow~\citep{gigaflow} and PufferDrive~\citep{cornelisse2025selfplay} collect billions of closed-loop interactions with reactive traffic that evolves with the policy under training.
However, because all agents are controlled by the same policy, they can converge on conventions that unfamiliar road users do not follow.
BehaviorBench~\citep{distelzweig2026behaviorbench} demonstrates this behavioral overfitting: self-play policies degrade under other traffic models such as IDM~\citep{treiber2000idm} and log replay, which are not adversarial by design.
Unlike the policies in these frameworks, deployable policies must also respect the comfort limits of their passengers to ensure a viable ride quality.
Comfort-bounded action spaces~\citep{rothenhausler2026comfort} rule out infeasible last-moment evasions, so a policy can no longer rescue an interaction once surrounding traffic breaks the expected convention and must anticipate the deviation early.
Self-play never teaches this because its partners behave as expected. Thus, overfitting is much stronger under comfort constraints, as we show in Sec.~\ref{subsec:overfitting}.
Our goal is to train policies that interact robustly with unseen behavior, addressing this overfitting in deployable, comfort-constrained settings while also benefiting policies with unconstrained driving dynamics.

\begin{figure*}[t]
\centering
\begin{tikzpicture}[x=1cm,y=1cm,>=Stealth,font=\scriptsize]
\definecolor{proC}{HTML}{2A78D6}
\definecolor{advC}{HTML}{EB6834}
\definecolor{bgC}{HTML}{8A8A86}
\definecolor{penC}{HTML}{E34948}
\colorlet{road}{gray!12}

\def\drawroad#1#2{
  \begin{scope}[shift={(#1,#2)}]
    \fill[road,rounded corners=2.5pt] (0,0) rectangle (2.8,1.2);
    \draw[gray!35,rounded corners=2.5pt,line width=0.3pt] (0,0) rectangle (2.8,1.2);
    \draw[white,line width=1.1pt] (0.06,0.14)--(2.74,0.14);
    \draw[white,line width=1.1pt] (0.06,1.06)--(2.74,1.06);
    \draw[white,line width=0.9pt,dash pattern=on 5pt off 4pt] (0.06,0.6)--(2.74,0.6);
  \end{scope}}
\def\car#1#2#3#4{
  \begin{scope}[shift={(#1,#2)}]
    \fill[#3,rounded corners=1.4pt] (-0.23,-0.115) rectangle (0.23,0.115);
    \fill[white,opacity=0.22,rounded corners=0.6pt] (0.10,-0.065) rectangle (0.19,0.065);
    \draw[black!60,rounded corners=1.4pt,line width=0.25pt] (-0.23,-0.115) rectangle (0.23,0.115);
    \node[white,font=\tiny\bfseries] at (-0.04,0) {#4};
  \end{scope}}
\def\ghostcar#1#2#3{
  \begin{scope}[shift={(#1,#2)}]
    \draw[#3!60,rounded corners=1.4pt,line width=0.5pt,dash pattern=on 1.6pt off 1.4pt]
      (-0.23,-0.115) rectangle (0.23,0.115);
  \end{scope}}

\tikzset{panel/.style={rounded corners=4pt,draw=black!20,fill=black!2,line width=0.5pt}}
\draw[panel] (-2.30, 2.14) rectangle (12.30, 4.62);   
\draw[panel] (-2.30,-1.80) rectangle ( 5.00, 1.98);   
\draw[panel] ( 5.40,-1.80) rectangle (12.30, 1.98);   

\foreach \y/\c/\t in {3.80/proC/{Protagonist ($\pi_P$)},
                      3.40/advC/{Adversary ($\pi_A$)},
                      3.00/bgC/{Background}}{
    \fill[\c,rounded corners=1pt] (-2.20, \y-0.09) rectangle (-1.92, \y+0.09);
    \node[right, font=\scriptsize] at (-1.92, \y) {\t};}

\foreach \x/\t/\s in {1.4/1/{cruising}, 4.5/5/{gap closes},
                      7.6/9/{protagonist sees risk}, 10.7/13/{protagonist yields}}{
  \node[anchor=south,align=center,font=\scriptsize] at (\x, 3.90) {$t=\t$\\[-1pt]\textit{\s}};}

\node[anchor=north west,align=left,font=\tiny] at (-2.16, 4.56)
  {\textbf{(a) Closed-loop rollout}};

\foreach \x in {0, 3.1, 6.2, 9.3} { \drawroad{\x}{2.6} }

\begin{scope}[shift={(0,2.6)}]           
  \car{0.4}{0.35}{proC}{P} \car{1.4}{0.85}{advC}{A} \car{0.25}{0.85}{bgC}{B}
  \draw[proC,thick,->] (0.68,0.35)--(1.05,0.35);
  \draw[advC,thick,->] (1.68,0.85)--(2.05,0.85);
  \draw[bgC,semithick,->] (0.53,0.85)--(0.8,0.85);
\end{scope}
\begin{scope}[shift={(3.1,2.6)}]         
  \car{1.0}{0.35}{proC}{P}
  \begin{scope}[rotate around={-25:(1.7,0.72)}] \car{1.7}{0.72}{advC}{A} \end{scope}
  \car{0.7}{0.85}{bgC}{B}
  \draw[proC,thick,->] (1.28,0.35)--(1.62,0.35);
  \draw[advC,thick,->] (1.78,0.6) to[out=-35,in=170] (2.25,0.35);
  \draw[bgC,semithick,->] (0.98,0.85)--(1.25,0.85);
\end{scope}
\begin{scope}[shift={(6.2,2.6)}]         
  \car{1.35}{0.35}{proC}{P} \car{1.95}{0.35}{advC}{A} \car{1.2}{0.85}{bgC}{B}
  \draw[proC,thick,->] (1.63,0.35)--(1.72,0.35);
  \node[proC,font=\tiny,anchor=south] at (1.40,-0.30) {protagonist brakes};
  \draw[advC,thick,->] (2.23,0.35)--(2.60,0.35);
  \draw[bgC,semithick,->] (1.48,0.85)--(1.75,0.85);
\end{scope}
\begin{scope}[shift={(9.3,2.6)}]         
  \car{1.15}{0.35}{proC}{P} \car{2.35}{0.35}{advC}{A} \car{1.7}{0.85}{bgC}{B}
  \draw[bgC,semithick,->] (1.98,0.85)--(2.25,0.85);
  \draw[advC,thick,->] (2.63,0.35)--(2.74,0.35);
  \node[proC,font=\tiny\bfseries,anchor=south] at (1.40,-0.30) {no collision};
\end{scope}

\node[anchor=north west,align=left,font=\tiny] at (-2.16, 1.92)
  {\textbf{(b) Counterfactual value query}};

\begin{scope}[shift={(0.10,0.62)}]
  \fill[road,rounded corners=2pt] (0,0) rectangle (1.7,0.9);
  \draw[gray!35,rounded corners=2pt,line width=0.3pt] (0,0) rectangle (1.7,0.9);
  \draw[white,line width=0.8pt,dash pattern=on 4pt off 3pt] (0.05,0.45)--(1.65,0.45);
  \car{0.45}{0.24}{proC}{P} \car{1.22}{0.24}{advC}{A} \car{0.42}{0.67}{bgC}{B}
\end{scope}
\node[font=\scriptsize,anchor=east] at (-0.02, 1.07) {$o_{t,j}$};

\begin{scope}[shift={(0.10,-0.85)}]
  \fill[road,rounded corners=2pt] (0,0) rectangle (1.7,0.9);
  \draw[gray!35,rounded corners=2pt,line width=0.3pt] (0,0) rectangle (1.7,0.9);
  \draw[white,line width=0.8pt,dash pattern=on 4pt off 3pt] (0.05,0.45)--(1.65,0.45);
  \car{0.45}{0.24}{proC}{P} \ghostcar{1.22}{0.24}{advC} \car{0.42}{0.67}{bgC}{B}
\end{scope}
\node[font=\scriptsize,anchor=east,align=right] at (-0.02, -0.40)
  {$o_{t,j}^{(-i)}$\\[-1pt]\textcolor{black!55}{\tiny only $A$ masked}};

\node[draw,rounded corners=2pt,fill=proC!8,draw=proC!70,line width=0.5pt,
      minimum width=0.85cm,minimum height=0.52cm,font=\small] (cfull) at (2.72, 1.07) {$V_{\pi_P}$};
\node[draw,rounded corners=2pt,fill=proC!8,draw=proC!70,line width=0.5pt,
      minimum width=0.85cm,minimum height=0.52cm,font=\small] (cmask) at (2.72,-0.40) {$V_{\pi_P}$};
\draw[proC!45,line width=0.5pt,dash pattern=on 1.6pt off 1.6pt]
  (cfull.south) -- (cmask.north);
\node[font=\tiny,anchor=west,align=left,black!55] at (2.80,0.335)
  {same frozen critic,\\no gradient};

\draw[->,proC,thick] (1.86, 1.07) -- (cfull.west);
\draw[->,proC,thick,dash pattern=on 1.8pt off 1.6pt] (1.86,-0.40) -- (cmask.west);

\node[font=\scriptsize,proC] (vfull) at (4.08, 1.07) {$V_{\pi_P}(o_{t,j})$};
\node[font=\scriptsize,proC] (vmask) at (4.08,-0.40) {$V_{\pi_P}(o_{t,j}^{(-i)})$};
\draw[->,proC,thick] (cfull.east) -- (vfull.west);
\draw[->,proC,thick,dash pattern=on 1.8pt off 1.6pt] (cmask.east) -- (vmask.west);

\node[anchor=north,align=center,font=\scriptsize] at (1.69,-0.92)
  {$\dV_{t,j}^{(-i)}\;=\;V_{\pi_P}(o_{t,j}^{(-i)})\;-\;V_{\pi_P}(o_{t,j})$\\[2pt]
   \textcolor{black!60}{\tiny dense, pair-specific reward term}};

\node[anchor=north west,align=left,font=\tiny] at (5.55,1.92)
  {\textbf{(c) Adversary reward along the same rollout}};

\fill[advC!8,rounded corners=2pt] (7.85,-0.95) rectangle (10.45,1.07);
\draw[advC!35,line width=0.5pt,dash pattern=on 2pt off 1.6pt] (7.85,-0.95)--(7.85,1.07);
\draw[advC!35,line width=0.5pt,dash pattern=on 2pt off 1.6pt] (10.45,-0.95)--(10.45,1.07);
\node[advC,font=\tiny\bfseries,anchor=south] at (9.15,1.08) {dangerous situation};
\draw[advC!55,line width=0.5pt,<->] (7.90,0.98)--(10.40,0.98);
\node[black!55,font=\tiny,anchor=south west,align=left] at (10.52,0.45)
  {situation over:\\protagonist has yielded,\\bonus decays};

\draw[->,semithick] (6.20,-0.95) -- (11.45,-0.95) node[right,font=\tiny] {$t$};
\draw[->,semithick] (6.20,-1.12) -- (6.20,1.15);
\node[anchor=east,font=\tiny] at (6.15,-0.95) {$0$};

\foreach \t/\yo in {1/-1.56, 2/-1.53, 3/-1.49, 4/-1.40, 5/-1.22, 6/-0.88, 7/-0.45,
                   8/0.05, 9/0.86, 10/0.70, 11/0.40, 12/-0.10, 13/-0.62, 14/-1.15,
                   15/-1.48}{
  \pgfmathsetmacro\xt{6.225+0.325*\t}\pgfmathsetmacro\y{0.24+0.7*\yo}
  \draw[advC!40,line width=0.6pt] (\xt,-0.95) -- (\xt,\y);
  \fill[advC] (\xt,\y) circle (1.4pt);}
\node[advC,font=\tiny\bfseries,anchor=east] at (8.62,0.45) {$\beta\,\dV_{t,j}^{(-i)}$};
\node[black!55,font=\tiny,anchor=west] at (6.28,0.80) {one reward per step};

\foreach \x/\v/\yo/\s in {6.55/1/-1.56/{cruising}, 7.85/5/-1.22/{gap closes},
                         9.15/9/0.86/{\begin{tabular}[t]{@{}c@{}}protagonist\\sees risk\end{tabular}}, 10.45/13/-0.62/{\begin{tabular}[t]{@{}c@{}}protagonist\\[-2pt]yields\end{tabular}}}{
  \pgfmathsetmacro\y{0.24+0.7*\yo}
  \fill[white] (\x,\y) circle (1.7pt);
  \draw[advC,line width=0.7pt] (\x,\y) circle (1.7pt);
  \node[anchor=north,align=center,font=\tiny,black!65] at (\x,-1.07)
    {$t{=}\v$\\[-2pt]\textit{\s}};}

\end{tikzpicture}
\caption{\textbf{\method{} in one rollout.} \emph{(a)} The adversary closes a gap and the protagonist yields: an interaction without collision.
\emph{(b)} At every step, the protagonist's critic is queried on its true observation and with \emph{only} the adversary masked. Their difference $\dV$ is a dense signal attributable to that partner.
\emph{(c)} The adversary is rewarded $\beta\dV$ per step, which rises while the situation is dangerous and decays once the protagonist has yielded, so the adversary must create and \emph{hold} pressure while avoiding collisions.}
\label{fig:cova_overview}
\end{figure*}
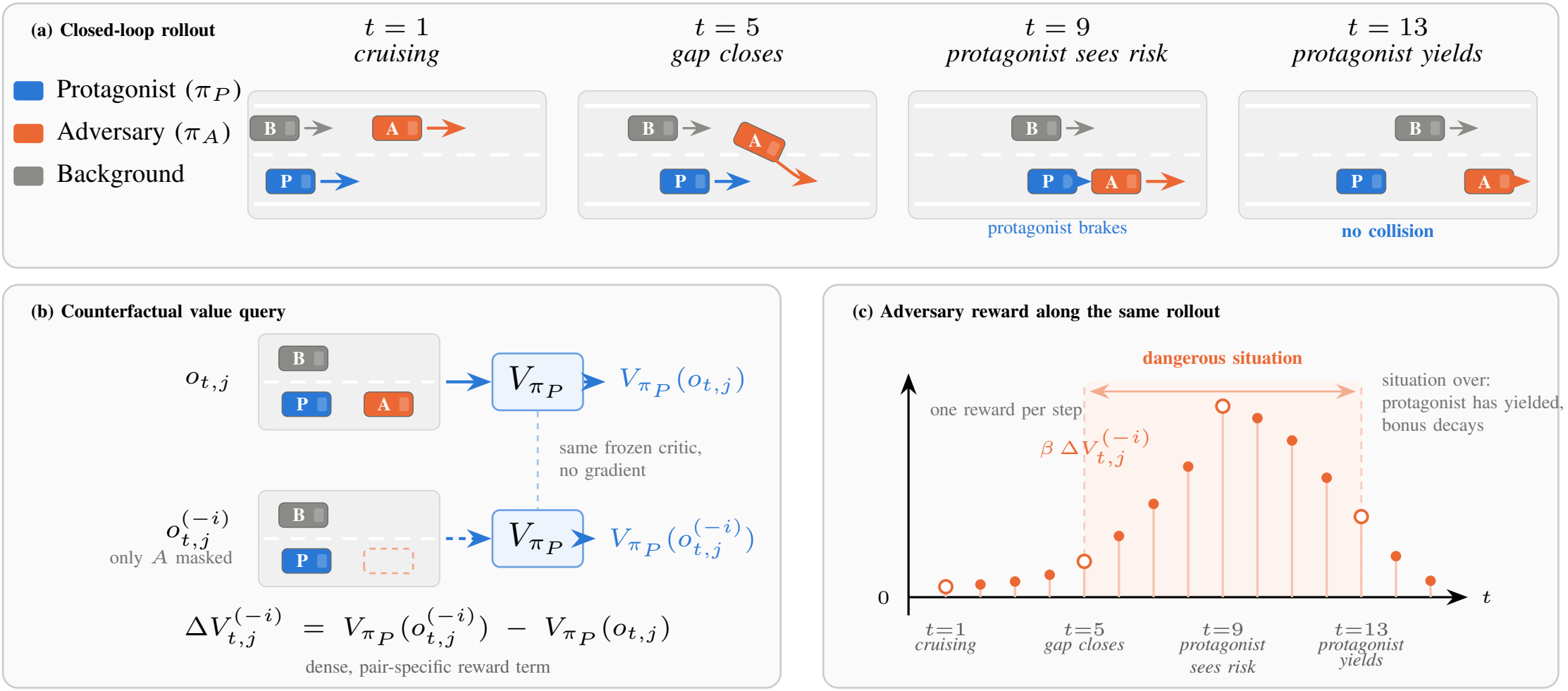

Adding more traffic models to training improves coverage, but no finite set of controllers exhausts the behaviors met at deployment.
Because an adaptive adversary dynamically targets the specific blind spots of the current policy, it provides a more systematic way to uncover these edge cases, but it faces two design problems.
First, adversarial approaches usually need a handcrafted failure objective that fixes a human-defined notion of harm that may not match the policy's actual weaknesses.
Second, its difficulty must be calibrated: a weak adversary adds little signal, whereas an overly aggressive one produces unavoidable failures and drives the protagonist towards overly conservative behavior.
Solvability constraints from unsupervised environment design~\citep{dennis2020paired,asymdrive} address the latter, but they require an additional teacher or antagonist policy with its own rollouts and use a differentiable simulator~\citep{asymdrive}.
Curricula that replay existing scenes or failures instead~\citep{jiang2021plr,wei2026counterplay} cannot create interactions the policy has never encountered.

We introduce \emph{Counterfactual Value-Guided Adversarial Training} (\method{}), an adversarial framework that combines a value difference based adversarial signal ($\dV$) with a complementary exploration incentive. \method{} measures adversarial pressure using the protagonist's own critic: the partner-masked value difference $\dV$ is the increase in predicted return when the assigned adversary is masked from the protagonist's observation (Fig.~\ref{fig:cova_overview}).
The adversary is rewarded for $\dV$ while constraining difficulty using the collision penalty, so it seeks difficult but recoverable interactions without a demonstrator, privileged expert, or differentiable simulator.
Because $\dV$ only exposes dangers that the critic can recognize, an exploration bonus additionally pushes the protagonist into rarely visited states.
We propose the following contributions:
\begin{itemize}
    \item we show that comfort-constrained self-play overfits to its own conventions;
    \item we introduce $\dV$, a dense metric that uses the protagonist's own critic to quantify how much the adversary degrades the protagonist's expected return, and show that this signal flags collisions early;
    \item we design a co-training objective that incentivizes the adversary using both the $\dV$ signal and a state-novelty bonus, while bounding the difficulty with a collision penalty to ensure the resulting scenarios remain solvable;
    \item we show that the resulting policy generalizes beyond its self-play partners to reactive, non-reactive, and long-tail traffic, and that \method{} improves policies with constrained and unconstrained dynamics.
\end{itemize}

\section{Related Work}
\label{sec:related_work}
\subsection{Self-Play and Behavioral Overfitting}
\label{subsec:selfplay_overfitting}
Large-scale self-play is the basis for recent driving policies~\citep{gigaflow,cornelisse2025selfplay}, and BehaviorBench~\citep{distelzweig2026behaviorbench} shows that these policies overfit to their own learned conventions, degrading under IDM and log-replay traffic.
The standard multi-agent remedy is to diversify the co-players: Fictitious Self-Play~\citep{heinrich2015fictitious} addresses this by computing best responses to the average of past policies, and Robust Adversarial Populations~\citep{vinitsky2020population} train against a pool of adversaries.
Both widen the partner distribution but do not target the protagonist's specific weaknesses.
\method{} instead replaces a subset of partners with an adversary that is rewarded for the pressure it exerts on its assigned protagonist.

Domain and reward randomization~\citep{tobin2017domain} also broaden experience, but do not adaptively seek policy-specific weaknesses.

\subsection{Adversarial Scenario Generation}

Robust adversarial reinforcement learning (RARL)~\citep{pinto2017rarl} provides the overarching framework for adversarial robustness, casting training as a two-player zero-sum game in which an adversary benefits from the protagonist's loss. 
While effective in many control domains, in autonomous driving, a pure failure-seeking objective does not distinguish a challenging interaction from an unavoidable crash.
Therefore, the attack needs to be constrained in order to not exclusively produce trivial catastrophic failures.

Unsupervised environment design addresses this issue at the objective level by constructing curricula from agent performance. 
In particular, PAIRED~\citep{dennis2020paired} formalizes a protagonist--antagonist regret gap to avoid levels that neither policy can solve.

This principle is applied to autonomous driving in Asymmetric Self-Play~\citep{asymdrive}, where a teacher-adversary-student setup uses a differentiable collision loss to find attack vectors that only make the student policy fail. 
We simplify this formulation: we use a single shared protagonist network and a shared adversary, and drop the need for a differentiable simulator by extracting a dense learning signal directly from the learned value estimate.

Safety-critical scenario generators perturb logged scenes until an ego policy fails, while constraining the adversary to avoid unrealistic crashes using various methods: via gradient descent through a differentiable kinematic model~\citep{hanselmann2022king}, via RL agents that deform trajectories according to a human-driving skill prior~\citep{ransiek2024goose,stoler2025seal}, or by sampling and steering pretrained motion priors~\citep{zhang2023cat,nie2026sage}.
Unlike these, \method{} needs no privileged expert, motion prior, or offline trajectory bank: its adversary is a second policy co-trained online against the current protagonist.

\subsection{Curricula from Replayed Failures}

Self-play automatically adapts experience with respect to behavior as policies improve~\citep{silver2017mastering,cornelisse2025selfplay}, but the scenes themselves stay fixed.
PLR~\citep{jiang2021plr} and ACCEL~\citep{parker2022evolving} extend this principle to level replay and active level editing, where existing environments are mutated to generate novel layouts.
CounterPlay~\citep{wei2026counterplay} instead post-trains a reward-conditioned self-play driving policy on its own failures: it backtracks a failed episode to a critic-selected earlier state, re-drives it under alternative driving styles of the same policy, and distills verified successful retries into the deployment style.
It relies on a value-based signal to determine the start of an interaction but does not attribute it to a specific vehicle by masking.

Both approaches reuse situations the policy already encountered, whereas adversarial generation actively creates new interactions targeted at the current policy. 

\subsection{Credit Assignment}
COMA~\citep{foerster2018coma}, a multi-agent learning approach, uses a centralized Q-Function to calculate the marginal contribution of each agent's action to the overall performance. 
We extend this idea towards adversarial reinforcement learning for autonomous driving and use it to create a dense attributable adversarial learning signal.

As opposed to the problem setting in COMA, we do not try to improve credit assignment while achieving a common goal. 
Instead, our setting is adversarial, not collaborative.

\section{Method}
\label{sec:method}
\method{} trains an adversary to lower the return that the protagonist’s own critic predicts, attributed to it by masking, under an adaptive budget that keeps the adversary induced collision rate limited.
We define the two-policy setting (Sec.~\ref{sec:two_policy_driving}), the adversarial signal $\dV$ (Sec.~\ref{sec:counterfactual_pressure}), an exploration bonus (Sec.~\ref{sec:adversarial_exploration}), the adversary reward (Sec.~\ref{sec:adversary_reward}), and its budget (Sec.~\ref{sec:budget}).

\subsection{Two-Policy Driving Game}
\label{sec:two_policy_driving}

We consider a multi-agent driving simulator. At each timestep~$t$, every controlled agent~$k$ receives a local observation $o_{t,k}$, and samples an action $a_{t,k}$.
Following the terminology of RARL~\citep{pinto2017rarl}, we distinguish between two policies. The \emph{protagonist} $\pi_P$ is the driving policy we want to train and ultimately deploy. 
The \emph{adversary} $\pi_A$ is a co-trained policy whose purpose is to create challenging scenes for $\pi_P$ during training.
To identify and focus on its specific target among the surrounding traffic, $\pi_A$ is equipped with an additional target encoder that incorporates information about its assigned protagonist.
Each policy has its own value function (critic), $V_{\pi_P}$ and $V_{\pi_A}$, and both are trained using PPO~\citep{schulman2017proximal}. 
Parameters are shared among all agents controlled by the same policy but not across the two policies. 
$\pi_P$ maximizes the standard driving return, whereas $\pi_A$ maximizes its standard driving return augmented by the pressure signal defined below.
We use the same driving reward as BehaviorBench~\citep{distelzweig2026behaviorbench}, which pays $+1$ for reaching the logged goal (within $2$\,m) and $-0.5$ for a collision or for leaving the road. Each of these events removes the agent from the scene.

We select disjoint adversary--protagonist pairs by proximity of their logged trajectories and discard scenes without an interactive pair. 
In each pair, one agent is controlled by $\pi_A$, while the assigned target agent and all unpaired agents are steered by $\pi_P$.
This extends self-play as described in \citep{gigaflow}: $\pi_P$ still drives against copies of itself, but a subset of its partners is replaced by $\pi_A$, which tries to create difficult scenarios for its assigned protagonist agent.

\subsection{Counterfactual Pressure}
\label{sec:counterfactual_pressure}

Rewarding the adversary for collisions or for the protagonist's realized loss yields a pair-specific but sparse signal that arrives only once a failure has occurred, and it fixes a human-defined notion of harm.
The protagonist critic $V_{\pi_P}$ instead predicts at every step the expected discounted return $\mathbb{E}_{\pi_P}[\sum_{m=0}^\infty \gamma^m r_{t+m}]$, with $\gamma$ being the discount factor. While a value function theoretically evaluates the environment state $s_t$, our agents operate in a partially observable setting and estimate value from the local observation $o_{t,j}$ of agent~$j$ at timestep~$t$. However, this prediction depends on the whole scene and does not indicate which partner is responsible.
We attribute it to a single partner by masking that partner in the protagonist's observation while keeping the realized actions and trajectory fixed.
For each assigned pair $(i,j)$, we use $i$ to index the agent controlled by $\pi_A$ and $j$ to index its assigned protagonist agent, controlled by $\pi_P$. 
Let $o_{t,j}^{(-i)}$ denote the observation of protagonist agent~$j$ at timestep~$t$, with all features associated with adversary~$i$ masked. 

Using the protagonist critic $V_{\pi_P}$, we define the partner-specific value difference as
\begin{equation}
    \dV_{t,j}^{(-i)}
    =
    V_{\pi_P}\!\left(o_{t,j}^{(-i)}\right)
    -
    V_{\pi_P}\!\left(o_{t,j}\right).
    \label{eq:delta_value}
\end{equation}
A positive $\dV_{t,j}^{(-i)}$ indicates that $V_{\pi_P}$ predicts a higher return when the adversary~$i$ is masked, quantifying the value pressure that the critic associates with the adversary~$i$. 

Since the protagonist reward is a weighted sum of components, $r_{t}=\sum_n w_n\,r_{n,t}$, the critic's target decomposes by linearity of expectation into one term per component,
$V_{\pi_P}(o_{t,j})=\sum_n w_n\,\tilde V_n(o_{t,j})$ with $\tilde V_n(o_{t,j})=\mathbb{E}_{\pi_P}\big[\sum_{m=0}^\infty \gamma^m r_{n,t+m}\mid o_{t,j}\big]$. Therefore,
\begin{equation}
    \dV_{t,j}^{(-i)}
    =
    \sum_n w_n\Big[\tilde V_n\!\big(o_{t,j}^{(-i)}\big)-\tilde V_n\!\big(o_{t,j}\big)\Big].
    \label{eq:dv_decomposition}
\end{equation}
Since unaffected value components get cancelled out, $\dV_{t,j}^{(-i)}$ is essentially a weighted sum of only the changes in expected return that are linked to the presence of the adversary.

By relying on the critic's learned counterfactual predictions rather than manual heuristics, no failure mode requires a hand-written attribution rule. Every reward component, including events whose cause is hard to assign such as leaving the road, is credited to the adversary~$i$ by how much its presence changes the expected return, weighted by the protagonist's own trade-off $w_n$.

However, masking~$i$ only in the observation does not account for changed behavior in the past: the protagonist and surrounding traffic have already reacted to $i$ (e.g., by braking or yielding), so erasing $i$ in the observation alone can yield out-of-distribution data. Consequently, this causal mismatch can degrade the accuracy of the masked value predictions.

\subsection{Adversarial Exploration}
\label{sec:adversarial_exploration}
The pressure $\dV_{t,j}^{(-i)}$ is only non-zero where $V_{\pi_P}$ already recognizes the danger posed by adversary~$i$, so rarely visited scenes, where the critic is least reliable, receive no incentive.
We therefore additionally pay the adversary a novelty bonus for steering its assigned protagonist into states with high epistemic uncertainty, measured using random network distillation (RND)~\citep{burda2019rnd}.
A predictor network $\hat f_\psi$ is trained to regress the output of a fixed, randomly initialized target network $f$ on the observations of all agents controlled by $\pi_P$. Its prediction error
\begin{equation}
    e_{t,j}
    =
    \frac{1}{d}\left\lVert \hat f_\psi\!\left(o_{t,j}\right) - f\!\left(o_{t,j}\right)\right\rVert_2^2
    \label{eq:rnd_error}
\end{equation}
with output dimension $d$ remains large on observations that are rare in the protagonist's training data.
We normalize it by a running estimate $\sigma_e$ of its standard deviation to maintain a stable intrinsic reward scale as the predictor network adapts.

\subsection{Adversary Reward}
\label{sec:adversary_reward}

Agents controlled by $\pi_P$ keep the standard driving reward, $r^{\pi_P}_{t,j}=r_{\mathrm{drive},t,j}$ (Sec.~\ref{sec:two_policy_driving}).
Agents controlled by $\pi_A$ additionally receive the pressure on and the novelty of their assigned protagonist,
\begin{equation}
    r^{\pi_A}_{t,i}
    =
    r_{\mathrm{drive},t,i}
    +\beta\,\operatorname{clip}\!\big(\dV_{t,j}^{(-i)},0,1\big)
    +\lambda\,\frac{e_{t,j}}{\sigma_e},
    \label{eq:adversary_reward}
\end{equation}
where $\beta\geq0$ weights the pressure and $\lambda\geq0$ the novelty bonus.
\method{} introduces no collision bonus and keeps the adversary's own collision penalty.
Since both bonus terms are non-negative and paid only while both agents are alive, a collision removes the agent and incurs the penalty: colliding is never more attractive than holding a dangerous but recoverable situation.
Densifying a failure reward does not achieve this: shaping it with the protagonist's critic in temporal-difference form gives earlier feedback but leaves the adversary's optimal policy, including its incentive to crash, unchanged~\citep{ng1999policy}.

\subsection{Pressure Budget}
\label{sec:budget}
A fixed weight $\beta$ cannot maintain a consistent difficulty as both policies co-evolve: excessive pressure makes $\pi_P$ overly cautious, whereas insufficient pressure provides no useful training signal.
We therefore adapt $\beta$ online so that the collision rate between paired $\pi_A$ and $\pi_P$ agents tracks $\pi_P$'s nominal collision rate, measured in $10\%$ of training scenes that contain no adversary (\emph{probe scenes}).
Specifically, we decrease $\beta$ whenever an exponential moving average (EMA) of the adversary--protagonist collision rate exceeds the probe-scene collision rate, and increase it otherwise. We keep the exploration term's weight $\lambda$ fixed.
We apply the same schedule to the adversarial weight of all \method{} and RARL adversaries, so that they are compared at the same safety--speed trade-off.

\section{Experiments}
\label{sec:experiments}

Our experiments address four questions.
\textbf{(Q1)} Does self-play overfit to the conventions of its own traffic, and more so under comfort-constrained dynamics? (Sec.~\ref{subsec:overfitting})
\textbf{(Q2)} Does $\dV$ identify the partner that endangers the protagonist, before contact occurs? (Sec.~\ref{subsec:dv_signal})
\textbf{(Q3)} Does co-training with the $\dV$ adversary make the protagonist robust to unseen traffic at the same simulation budget, without making it conservative? (Sec.~\ref{subsec:main_results})
\textbf{(Q4)} Which ingredients of \method{} are necessary, and how does it compare with other ways of generating hard training experience? (Sec.~\ref{subsec:alternatives})

\subsection{Experimental Setup}
\label{subsec:setup}

\paragraph{Simulator and training}
We use the GPU-batched PufferDrive simulator with scenes from the Waymo Open Motion Dataset (WOMD)~\citep{ettinger2021womd}. 
We focus on the comfort-constrained bicycle model~\citep{rothenhausler2026comfort}, which bounds acceleration and steering rate to the human-driving comfort limits of~\citep{bae2022selfdrivinglikehumandriver}, so agents cannot exploit infeasible evasive maneuvers.
We additionally evaluate the unconstrained classic model of BehaviorBench~\citep{distelzweig2026behaviorbench}.
interPlan scores comfort against nuPlan's tighter limits, which the BehaviorBench bounds (longitudinal $[-5.1, 3.1]$\,m/s$^2$, lateral $5.6$\,m/s$^2$) exceed. For interPlan we therefore train the constrained policies with the same recipe but bounds inside nuPlan's (longitudinal $[-3.7, 2.2]$\,m/s$^2$, lateral $4.0$\,m/s$^2$).
Unless noted, policies are trained with PPO for $2\times10^9$ agent steps sampled from $80{,}000$ training scenes (3 seeds per variant).

\paragraph{Training variants}
The baseline is self-play, in which a single policy drives all agents. We refer to it as \emph{Comfort PPO} under comfort-constrained dynamics and as \emph{PPO} under classic dynamics.
\emph{\method{} (ours)} co-trains the protagonist $\pi_P$ and the value-guided adversary $\pi_A$ within the same $2\times10^9$-step simulation budget: every step taken by $\pi_A$ counts toward this budget, so $\pi_P$ receives only slightly more than half of the training transitions of self-play.

In Sec.~\ref{subsec:alternatives}, we compare against four families of alternatives: partner diversity (an untargeted co-player), failure-based adversaries (RARL~\citep{pinto2017rarl}), scenario generators (SAGE~\citep{nie2026sage}, CAT~\citep{zhang2023cat}, SEAL~\citep{stoler2025seal}), and failure replay (CounterPlay~\citep{wei2026counterplay}).
All online adversaries share the pressure budget of Sec.~\ref{sec:budget}.
Because SAGE, CAT, and SEAL perform best when post-training the $2\times10^9$-step checkpoints for an additional $10^9$ steps, and CounterPlay requires a reward-conditioned pretrained policy to generate alternative recovery maneuvers, we report each alongside a matched PPO-continued control.

\paragraph{Evaluation and metrics}
We evaluate frozen checkpoints on the held-out \emph{Interactive1k} and \emph{Random1k} WOMD splits ($1{,}000$ scenes each) of BehaviorBench~\citep{distelzweig2026behaviorbench} across diverse partner traffic: \emph{Self}, \emph{IDM}~\citep{treiber2000idm}, pretrained \emph{PPO}, non-reactive \emph{Expert} log replay, and style-conditioned PPO (\emph{Aggressive}, \emph{Normal}, and \emph{Cautious}), as well as the reactive long-tail benchmark \emph{interPlan}~\citep{hallgarten2024interplan}.
For reference, we also report the rule-based PDM-Closed planner~\citep{dauner2023parting} and BehaviorBench's PDM+PPO hybrid.
The hybrid executes PDM's proposals by default and hands control to the PPO policy only when none of them is viable.
Following BehaviorBench, each scenario yields binary outcomes for \emph{Goal} (G), \emph{Off-road} (O), \emph{Collision} (C), and \emph{At-fault collision} (AF, according to nuPlan rules), alongside three behavior sub-scores in $[0,1]$: comfort $S_{\mathrm{cmf}}$, lane alignment $S_{\mathrm{align}}$, and lane centering $S_{\mathrm{ctr}}$.
The \emph{benchmark score} combines them per scenario,
\begin{equation}
\mathrm{Score} = (1-\mathrm{AF})(1-\mathrm{O})\,\mathrm{G}\cdot\bigl(0.2\,S_{\mathrm{cmf}} + 0.5\,S_{\mathrm{align}} + 0.3\,S_{\mathrm{ctr}}\bigr),
\end{equation}
averaged over scenarios ($\times100$). Comfort-constrained dynamics satisfy $S_{\mathrm{cmf}}$ by construction, unlike classic PPO, so we also report G, C/AF, and $S_{\mathrm{cmf}}$ separately.
We call a difference \emph{significant} if it exceeds the seed standard deviation of both compared rows.

\begin{table*}[!t]
\centering
\caption{\textbf{BehaviorBench results on \textit{Interactive1k}.}
Sections (a) and (b) group policies by kinematic model ($2\times10^9$ steps unless noted; Score $\pm$ s.d.\ over 3 seeds where given). For style-conditioned partners, only the score is provided. Italic rows indicate our methods. Bold values denote the best performance per section, specifically the lowest At-fault Collision Rate (AF) for the Collision/At-fault (C/AF) rates. $S_{\mathrm{cmf}}$ is reported $\times100$.
$^{*}$Post-trained from Comfort PPO for another $10^9$ agent steps.}
\label{tab:bbv2}
\resizebox{\textwidth}{!}{
\newcolumntype{S}{>{\columncolor{gray!12}}c}
\newcolumntype{A}{>{\columncolor{gray!25}}c}
\begin{tabular}{l Scc Scc Scc SSS!{\hspace{1.2em}}Accc}
\toprule
& \multicolumn{3}{c}{PPO} & \multicolumn{3}{c}{IDM} & \multicolumn{3}{c}{Expert} & \multicolumn{3}{c}{Style-cond.\ PPO (Score$\uparrow$)} & \multicolumn{4}{c}{All Traffic (Avg.)}\\
\cmidrule(lr){2-4}\cmidrule(lr){5-7}\cmidrule(lr){8-10}\cmidrule(lr){11-13}\cmidrule(lr){14-17}
Ego planner & Score$\uparrow$ & G$\uparrow$ & C/AF$\downarrow$ & Score$\uparrow$ & G$\uparrow$ & C/AF$\downarrow$ & Score$\uparrow$ & G$\uparrow$ & C/AF$\downarrow$ & Caut. & Norm. & Aggr. & Score$\uparrow$ & G$\uparrow$ & C/AF$\downarrow$ & $S_{\mathrm{cmf}}\uparrow$\\
\midrule
\multicolumn{17}{l}{\textbf{(a)}~\textsc{Classic}: unconstrained BehaviorBench dynamics}\\
\cmidrule(lr){1-17}
IDM$^{}$ & $20.6$ & $20.3$ & $7.2/1.5$ & $15.1$ & $15.4$ & $3.4/\mathbf{1.7}$ & $12.2$ & $12.4$ & $32.3/3.6$ & $5.4$ & $8.0$ & $11.2$ & $12.1$ & $12.2$ & $19.8/5.3$ & $\mathbf{92.4}$\\
PDM$^{}$ & $29.2$ & $29.4$ & $4.6/0.9$ & $24.1$ & $24.8$ & $3.7/\mathbf{1.7}$ & $20.7$ & $21.2$ & $27.4/\mathbf{3.1}$ & $8.4$ & $14.0$ & $20.8$ & $19.5$ & $20.0$ & $16.8/\mathbf{3.4}$ & $85.9$\\
SMART$^{}$ & $33.8$ & $39.9$ & $8.8/2.2$ & $28.1$ & $34.0$ & $16.9/14.3$ & $38.3$ & $46.4$ & $19.3/8.7$ & $10.0$ & $18.8$ & $23.7$ & $25.4$ & $30.6$ & $28.4/17.0$ & $48.4$\\
PPO & $61.0\pm1.6$ & $97.0$ & $0.7/0.6$ & $42.6\pm0.3$ & $72.5$ & $17.1/12.3$ & $37.7\pm0.6$ & $61.9$ & $32.2/25.3$ & $43.0\pm0.4$ & $43.8\pm0.8$ & $47.0\pm0.9$ & $45.8\pm0.6$ & $76.3$ & $17.0/10.4$ & $16.0$\\
PDM+PPO & $\mathbf{75.6\pm0.4}$ & $96.5$ & $1.0/\mathbf{0.5}$ & $58.7\pm0.8$ & $75.3$ & $5.8/3.6$ & $\mathbf{57.8\pm1.0}$ & $\mathbf{74.0}$ & $15.6/10.6$ & $44.1\pm1.1$ & $51.0\pm0.8$ & $56.3\pm1.3$ & $57.3\pm0.9$ & $76.9$ & $11.7/5.0$ & $38.6$\\
\cmidrule(lr){1-17}
\textit{PPO + \method{}} & $60.3\pm0.2$ & $\mathbf{97.5}$ & $0.5/\mathbf{0.5}$ & $46.4\pm0.8$ & $\mathbf{79.8}$ & $10.2/7.1$ & $39.7\pm1.4$ & $66.2$ & $28.9/22.5$ & $43.0\pm1.1$ & $45.9\pm1.2$ & $48.4\pm0.6$ & $47.3\pm0.8$ & $\mathbf{80.3}$ & $14.1/7.9$ & $16.3$\\
\textit{PDM+PPO + \method{}} & $74.9\pm0.3$ & $96.0$ & $1.0/\mathbf{0.5}$ & $\mathbf{60.3\pm0.7}$ & $78.0$ & $4.7/3.0$ & $57.1\pm0.2$ & $73.6$ & $17.3/11.6$ & $\mathbf{45.1\pm1.0}$ & $\mathbf{51.5\pm0.4}$ & $\mathbf{57.0\pm0.7}$ & $\mathbf{57.7\pm0.3}$ & $78.0$ & $10.8/4.7$ & $38.6$\\
\addlinespace[0.8em]
\multicolumn{17}{l}{\textbf{(b)}~\textsc{Constrained}: comfort-constrained dynamics}\\
\cmidrule(lr){1-17}
Comfort PPO & $76.9\pm0.2$ & $88.7$ & $4.2/1.9$ & $43.9\pm1.6$ & $51.1$ & $39.1/34.5$ & $58.6\pm1.7$ & $67.7$ & $22.7/16.0$ & $32.4\pm0.2$ & $40.9\pm0.3$ & $52.1\pm0.5$ & $50.8\pm0.5$ & $59.0$ & $31.0/21.1$ & $100.0$\\
Comfort PPO, PPO continued$^{*}$ & $\mathbf{77.3\pm0.2}$ & $\mathbf{89.1}$ & $4.2/1.8$ & $43.5\pm1.6$ & $50.7$ & $39.2/35.3$ & $57.6\pm1.1$ & $66.6$ & $24.0/16.7$ & $32.5\pm0.3$ & $40.0\pm0.8$ & $52.0\pm0.8$ & $50.5\pm0.5$ & $58.6$ & $31.6/21.7$ & $100.0$\\
Comfort PPO + SAGE~\citep{nie2026sage}$^{*}$ & $75.3\pm0.8$ & $87.1$ & $4.2/\mathbf{1.6}$ & $55.9\pm1.3$ & $65.4$ & $8.6/\mathbf{5.3}$ & $58.9\pm1.7$ & $68.7$ & $15.0/7.3$ & $30.9\pm1.0$ & $43.9\pm0.7$ & $52.9\pm0.9$ & $52.9\pm0.3$ & $61.8$ & $19.5/\mathbf{9.8}$ & $100.0$\\
Comfort PPO + CAT~\citep{zhang2023cat}$^{*}$ & $76.0\pm0.4$ & $87.4$ & $4.5/2.0$ & $57.3\pm1.1$ & $66.6$ & $10.4/6.9$ & $59.9\pm1.6$ & $69.4$ & $15.2/\mathbf{6.3}$ & $32.3\pm0.5$ & $45.0\pm1.0$ & $\mathbf{53.6\pm0.6}$ & $54.0\pm0.7$ & $62.7$ & $20.2/10.1$ & $100.0$\\
Comfort PPO + SEAL~\citep{stoler2025seal}$^{*}$ & $76.3\pm1.1$ & $88.1$ & $4.4/2.1$ & $57.5\pm1.2$ & $67.1$ & $10.5/6.8$ & $58.8\pm2.1$ & $68.3$ & $16.0/6.9$ & $32.8\pm1.0$ & $45.2\pm0.4$ & $52.8\pm1.4$ & $53.9\pm0.3$ & $62.7$ & $20.1/10.0$ & $100.0$\\
\cmidrule(lr){1-17}
\textit{Comfort PPO + \method{}} & $75.0\pm0.6$ & $86.7$ & $3.9/\mathbf{1.6}$ & $\mathbf{58.3\pm1.0}$ & $\mathbf{67.5}$ & $12.0/9.5$ & $\mathbf{62.4\pm0.8}$ & $\mathbf{72.0}$ & $14.0/6.4$ & $\mathbf{34.8\pm1.1}$ & $\mathbf{46.4\pm0.4}$ & $\mathbf{53.6\pm1.0}$ & $\mathbf{55.1\pm0.5}$ & $\mathbf{64.1}$ & $19.7/9.9$ & $100.0$\\
\bottomrule
\end{tabular}}
\end{table*}

\begin{table*}[!t]
\centering
\caption{\textbf{interPlan results} ($80$ reactive scenarios on nuPlan maps; mean $\pm$ s.d.\ over 3 seeds). All policies are trained on WOMD only. \textsc{Constrained} policies use nuPlan's comfort bounds (Sec.~\ref{subsec:setup}). Bold: best per block.}
\label{tab:interplan_bbv2}
\newcolumntype{A}{>{\columncolor{gray!25}}c}
\resizebox{\textwidth}{!}{%
\begin{tabular}{lAcccccccccccc}
\toprule
Method & Score & No at-fault coll. & TTC & Drivable & Direction & Comfort & Making progress & Ego progress & Speed limit & Lane change to goal & Stopped vehicle & Constr.\ zone & Pedestrian\\
\midrule
\multicolumn{14}{l}{\textbf{(a)}~\textsc{Classic}: unconstrained BehaviorBench dynamics}\\
\cmidrule(lr){1-14}
PPO & $34.1\pm1.4$ & $76.5\pm3.2$ & $36.7\pm0.7$ & $82.5\pm5.0$ & $46.5\pm1.3$ & $0.0\pm0.0$ & $95.0\pm1.2$ & $83.4\pm4.3$ & $84.4\pm1.7$ & $\mathbf{88.4\pm1.1}$ & $82.2\pm6.9$ & $96.7\pm5.8$ & $\mathbf{100.0\pm0.0}$\\
PDM+PPO & $\mathbf{42.9\pm0.4}$ & $97.1\pm0.7$ & $90.0\pm0.0$ & $98.8\pm1.2$ & $\mathbf{95.2\pm1.0}$ & $87.5\pm0.0$ & $80.8\pm0.7$ & $44.6\pm0.2$ & $\mathbf{100.0\pm0.0}$ & $69.0\pm0.4$ & $35.6\pm1.9$ & $20.0\pm0.0$ & $\mathbf{100.0\pm0.0}$\\
\cmidrule(lr){1-14}
PPO + \method{} (ours) & $42.1\pm0.9$ & $85.0\pm2.3$ & $43.8\pm2.2$ & $87.1\pm2.6$ & $50.0\pm4.4$ & $0.0\pm0.0$ & $\mathbf{97.9\pm0.7}$ & $\mathbf{86.2\pm2.0}$ & $84.2\pm1.8$ & $88.0\pm1.7$ & $\mathbf{90.0\pm6.7}$ & $\mathbf{100.0\pm0.0}$ & $\mathbf{100.0\pm0.0}$\\
PDM+PPO + \method{} (ours) & $42.6\pm0.7$ & $\mathbf{97.9\pm1.4}$ & $\mathbf{90.4\pm0.7}$ & $\mathbf{100.0\pm0.0}$ & $94.0\pm1.0$ & $\mathbf{87.9\pm0.7}$ & $80.8\pm0.7$ & $44.7\pm0.4$ & $\mathbf{100.0\pm0.0}$ & $68.7\pm0.8$ & $35.6\pm1.9$ & $20.0\pm0.0$ & $\mathbf{100.0\pm0.0}$\\
\addlinespace[0.8em]
\multicolumn{14}{l}{\textbf{(b)}~\textsc{Constrained}: comfort-constrained dynamics with nuPlan comfort bounds}\\
\cmidrule(lr){1-14}
Comfort PPO & $37.1\pm4.4$ & $70.2\pm2.0$ & $57.5\pm4.3$ & $65.4\pm14.2$ & $\mathbf{54.8\pm6.9}$ & $92.1\pm1.4$ & $\mathbf{94.2\pm0.7}$ & $76.2\pm2.0$ & $\mathbf{95.8\pm1.2}$ & $82.3\pm4.3$ & $\mathbf{78.9\pm8.4}$ & $80.0\pm0.0$ & $\mathbf{93.3\pm11.5}$\\
\cmidrule(lr){1-14}
Comfort PPO + \method{} (ours) & $\mathbf{47.8\pm2.3}$ & $\mathbf{87.9\pm2.9}$ & $\mathbf{81.2\pm1.2}$ & $\mathbf{79.6\pm0.7}$ & $49.0\pm1.0$ & $\mathbf{93.8\pm1.2}$ & $93.8\pm1.2$ & $\mathbf{79.2\pm0.8}$ & $94.0\pm0.5$ & $\mathbf{90.0\pm1.4}$ & $72.2\pm1.9$ & $\mathbf{86.7\pm5.8}$ & $90.0\pm0.0$\\
\bottomrule
\end{tabular}}
\end{table*}

\subsection{Self-Play Overfits to Its Own Conventions}
\label{subsec:overfitting}

\begin{figure}[t]
\centering
\includegraphics[width=\columnwidth]{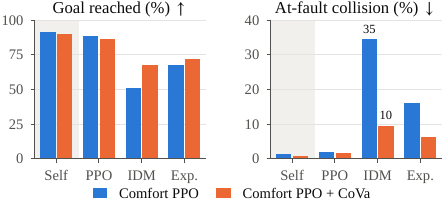}
\caption{\textbf{Self-play overfits to its own conventions.} Goal and at-fault collision rates of Comfort PPO with
and without \method{}. We evaluate both policies against copies of themselves (\emph{Self}, shaded) and against BehaviorBench partner traffic steered by different policies (Interactive1k, 3 seeds, $2\times10^9$ steps).}
\label{fig:overfitting}
\end{figure}

Comfort PPO drives well only next to partners that follow its own conventions: it rarely fails in self-play and does almost as well against PPO traffic, which is itself a self-play policy trained with the same reward (Fig.~\ref{fig:overfitting}, blue bars).
Under unfamiliar traffic such as IDM, expert log replay, or style-conditioned agents, however, its score drops sharply and at-fault collisions increase, most strongly under IDM, where only about half of the scenes reach the goal.
Unconstrained PPO shows a similar but clearly weaker drop (Table~\ref{tab:bbv2}), so overfitting is stronger under comfort constraints.
Without comfort limits, a policy can still escape a convention-breaking partner with a hard brake or sharp swerve, whereas the comfort-constrained policy has to anticipate the deviation.
Non-reactive log replay, whose agents ignore the ego under either dynamics, hurts the classic policy performance about as much as IDM.

\subsection{Is $\dV$ a Meaningful Signal for Risk?}
\label{subsec:dv_signal}

\begin{figure}[t]
\centering
\includegraphics[width=\columnwidth]{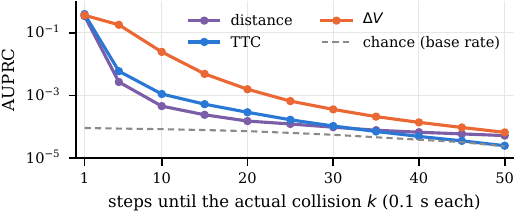}
\caption{\textbf{$\dV$ flags upcoming pairwise collisions early.} Self-play rollouts on held-out maps ($1{,}194$ pair collisions). 
AUPRC of a per-quantity logistic regression predicting a later collision, for pairs $k$ steps before contact vs.\ all never-colliding pairs. 
Dashed: chance level.}
\label{fig:dv_collision_prediction}
\end{figure}

Since the adversary is paid $\dV$, we verify that $\dV$ ranks partners by the risk they pose.
We roll out a plain self-play policy, compute $\dV_{t,j}^{(-i)}$ for every agent~$j$ and each partner~$i$ that the pair selection would assign to it, and predict whether the pair collides at any later point. Time-to-collision (TTC) and distance serve as baselines (Fig.~\ref{fig:dv_collision_prediction}).
At the moment of contact, all three perform similarly.
Already half a second before contact, the Area Under the Precision-Recall Curve (AUPRC) of TTC and distance drops by two orders of magnitude, while $\dV$ stays more than an order of magnitude higher. It remains above both up to $50$\,steps ahead, whereas TTC and distance reach chance level after about $30$\,steps.
Masking a partner in the critic thus isolates partner-specific risk well before the situation becomes critical, yielding a much denser training signal for the adversary.

\subsection{\method{} Improves Robustness to Unseen Traffic}
\label{subsec:main_results}

\begin{figure*}[t]
\centering
\includegraphics[width=\textwidth]{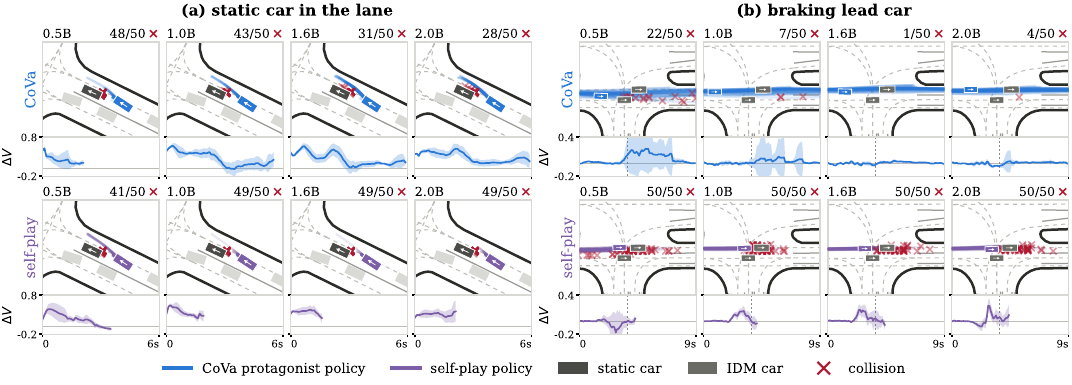}
\caption{\textbf{Qualitative rollouts of \method{} vs self-play throughout training} on held-out maps ($50$ rollouts per panel; lines: trajectories, $\times$: collisions; header: training steps and collisions out of $50$; below: $\dV$ of the scene car under the policy's own critic, mean $\pm$ std). \textbf{(a)} A static car ahead. \textbf{(b)} A car slowing before an intersection among IDM traffic (cars drawn at $3.7$\,s, dashed line in the $\Delta V$ plot).}
\label{fig:qual_failure_cases}
\end{figure*}

\paragraph{Comfort-constrained dynamics}
At the same simulation budget, \method{} significantly raises the average score, most strongly under IDM (Table~\ref{tab:bbv2}).
The gain comes from safer, not more hesitant, driving: goal reaching increases while the mean at-fault collision rate across traffic types is roughly halved, with similar gains on Random1k.
The only exception is PPO traffic, which shares the baseline's own conventions (Sec.~\ref{subsec:overfitting}) and on which no post-training variant except continued PPO improves either.
On interPlan, which the WOMD-trained policies face zero-shot, \method{} significantly raises both the score and the rate of scenarios without at-fault collisions (Table~\ref{tab:interplan_bbv2}), so that the raw comfort-constrained policy significantly outscores every \textsc{Classic} row, including the PDM+PPO hybrid.
The hybrid is safer on most sub-scores, but PDM, which drives it almost entirely, rarely leaves its lane and stays behind stopped vehicles and construction zones, losing ego progress and lane changes to the goal.
Figure~\ref{fig:qual_failure_cases} illustrates the mechanism. 
In~(a), the self-play critic assigns the static car a high $\dV$ from the first step, yet the policy collides in nearly every run: self-play recognizes the risk but is not able to solve the situation. 
In \method{}, the protagonist increasingly passes the car while $\dV$ stays high as long as the policy's vulnerability persists. 
In runs that get past the car, $\dV$ drops sharply once the protagonist has passed it (after about $3$\,s), i.e., the critic attributes the risk to the car only while it can still cause a collision. 
In~(b), both critics assign the braking IDM car almost no risk until shortly before contact, and the self-play critic then reacts with an inconsistent sign, early in training even negative on average, although every run ends in a collision with that car. 
The \method{} protagonist learns to brake much earlier and keeps a safe distance, so $\dV$ stays low.

\paragraph{Classic dynamics}
With unconstrained dynamics (\textsc{Classic} block of Table~\ref{tab:bbv2}), the baseline is less overfit, and \method{} yields smaller gains with the same pattern: it significantly raises the IDM score and the average score and lowers the mean at-fault collision rate across traffic types.
On interPlan (Table~\ref{tab:interplan_bbv2}), the gain is larger. As under comfort constraints, both the score and the rate of scenarios without at-fault collisions rise significantly, bringing the raw policy on par with the PDM+PPO hybrid without giving up the progress that the hybrid trades for PDM's conservative proposals.
Combined with PDM, \method{} is on par with PDM+PPO, as PDM's proposals already handle most interactions and the fallback policy is rarely needed. PDM control, however, reduces ego progress (Table~\ref{tab:interplan_bbv2}).

\subsection{Comparison}
\label{subsec:alternatives}

\begin{table}[t]
\centering
\caption{\textbf{Ablation of the adversary's reward} (\textsc{Constrained}, $2\times10^9$ steps, $n=3$). CP: collision penalty. Score per traffic type; Avg.: mean $\pm$ s.d.}
\label{tab:ablation}
\resizebox{\columnwidth}{!}{%

\setlength{\tabcolsep}{2.5pt}
\newcolumntype{A}{>{\columncolor{gray!25}}c}
\begin{tabular}{l ccc ccccccA!{\hspace{0.6em}}A}
\toprule
& \multicolumn{3}{c}{Second policy} & \multicolumn{7}{c}{Interactive1k} & \multicolumn{1}{c}{Rand.}\\
\cmidrule(lr){2-4}\cmidrule(lr){5-11}\cmidrule(lr){12-12}
Variant & Adv.\ reward & CP & RND & PPO & IDM & Exp. & Caut. & Norm. & Aggr. & Avg. & Avg.\\
\midrule
Self-play & \multicolumn{3}{c}{\textit{none}} & $\mathbf{76.9}$ & $43.9$ & $58.6$ & $32.4$ & $40.9$ & $52.1$ & $50.8\pm0.5$ & $69.4\pm0.1$\\
Co-player & -- & \checkmark & $\times$ & $76.3$ & $44.9$ & $57.3$ & $31.2$ & $40.3$ & $51.9$ & $50.3\pm0.8$ & $69.0\pm0.3$\\
RARL & $-r^{\pi_P}$ & \checkmark & $\times$ & $74.2$ & $44.5$ & $58.3$ & $31.4$ & $41.2$ & $51.2$ & $50.1\pm1.0$ & $68.3\pm0.6$\\
\midrule
\multirow{3}{*}{\method{}} & $\dV$ & $\times$ & $\times$ & $75.5$ & $47.6$ & $60.3$ & $32.2$ & $42.5$ & $52.0$ & $51.7\pm1.0$ & $69.6\pm0.2$\\
& $\dV$ & \checkmark & $\times$ & $76.1$ & $57.0$ & $61.3$ & $33.8$ & $45.3$ & $53.2$ & $54.4\pm0.4$ & $70.9\pm0.2$\\
& $\dV$ & \checkmark & \checkmark & $75.0$ & $\mathbf{58.3}$ & $\mathbf{62.4}$ & $\mathbf{34.8}$ & $\mathbf{46.4}$ & $\mathbf{53.6}$ & $\mathbf{55.1\pm0.5}$ & $\mathbf{71.5\pm0.7}$\\
\bottomrule
\end{tabular}
}
\end{table}

\paragraph{Ablations}
An untargeted co-player and an RARL adversary rewarded for the protagonist's realized loss both remain at the level of self-play (Table~\ref{tab:ablation}): partner diversity alone does not break self-play conventions, and a reward for realized loss arrives only after a failure, which is too sparse to learn to create near-collisions without colliding.
Rewarding the predicted loss $\dV$, which is nonzero before contact, improves every traffic type except PPO. Importantly, this generalization only occurs if the adversary keeps its collision penalty.

The RND bonus adds a small further gain, significant on Interactive1k but not on Random1k.
Therefore, effective adversarial pressure must be \emph{dense}, \emph{attributed} to a single partner, and \emph{constrained} against collisions.

\begin{figure}[t]
\centering
\includegraphics[width=\columnwidth]{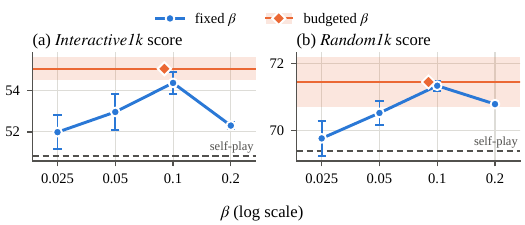}
\caption{\textbf{Fixed vs.\ budgeted pressure weight $\beta$} (\method{}, \textsc{Constrained}, $2\times10^9$ steps, $3$ seeds).
Benchmark score averaged over the six traffic types of Table~\ref{tab:ablation}; mean $\pm$ s.d.
Blue: $\beta$ held fixed, no budget. Orange band: the budget of Sec.~\ref{sec:budget}, marker at its time-averaged $\beta$. Dashed: self-play.}
\label{fig:fixbeta}
\end{figure}

Fig.~\ref{fig:fixbeta} replaces the budget of Sec.~\ref{sec:budget} by a fixed weight $\beta$, spaced by factors of two around the weight the budget settles at.
A fixed weight is sensitive: halving or doubling the best value already loses a clear part of the gain over self-play on both splits.
The budget needs no such search: its weight averages close to the best fixed one, and it matches that setting on Random1k and slightly exceeds it on Interactive1k.

\paragraph{Scenario generation}
SAGE, CAT, and SEAL approach \method{} only as post-training with $50\%$ more steps and a pretrained motion or skill prior, and still remain slightly below it in average score: they reach lower IDM at-fault rates, but also lower goal reaching (Table~\ref{tab:bbv2}).
SEAL's closed-loop adversary, which selects among the skills of a human-driving prior, performs on par with the offline generators.
The low at-fault rates of SAGE and CAT under expert traffic partly reflect training on non-reactively replayed trajectories, similar to expert log replay. For CAT, the curated interaction-heavy maps alone account for most of the gain.

\paragraph{Replaying failures}
Our reimplementation of CounterPlay~\citep{wei2026counterplay} reproduces its published gain over continued PPO on BehaviorBench's classic reward-conditioned anchor ($+7.0$ vs.\ $+7.9$ average score), but it repairs self-play failures, which are rare under comfort constraints (${\approx}5\%$ for Comfort PPO), and on a comfort-constrained reward-conditioned anchor it stays at the level of continued PPO.

\section{Discussion and Limitations}
\label{sec:discussion}

\paragraph{Self-regulation and blind spots}
Because $\dV$ is evaluated under the protagonist's own critic, it vanishes wherever the protagonist's predicted return no longer depends on the adversary, so the pressure an adversary can earn shrinks as $\pi_P$ resolves its weaknesses (Fig.~\ref{fig:qual_failure_cases}).
The budget additionally holds the adversary--protagonist collision rate at the protagonist's nominal one, so pressure follows the remaining weakness without exceeding the nominal level of risk and requires no search over $\beta$ (Fig.~\ref{fig:fixbeta}).
The same dependence creates blind spots: a critic that has never seen a dangerous situation cannot attribute risk to it.
RND steers the protagonist into rarely visited states until the critic learns to assess them, and its small gain (Sec.~\ref{subsec:alternatives}) suggests that it uncovers some of them.

\paragraph{Limitations}
Masking an adversary changes only the observation, not the simulation, so the masked input can lie off the critic's training distribution.
$\dV$ is therefore an attribution surrogate rather than a causal effect. Its use rests on the empirical finding that it flags collisions early (Sec.~\ref{subsec:dv_signal}).
Dangers that the critic does not represent remain invisible to $\dV$, and RND mitigates this only for rarely visited states.
\method{} slightly lowers performance against traffic that shares self-play's conventions, a trade-off for robustness elsewhere.
We do not evaluate the realism of the adversary, since it only shapes training and is never deployed.

\section{Conclusion}
\label{sec:conclusion}
We introduced \method{}, which rewards a co-trained adversary for the drop in return that the protagonist's own critic attributes to it by masking it in the observation, requiring no demonstrator, pretrained motion prior, or differentiable simulator.
Comfort-constrained self-play policies, whose conventions break most easily, become substantially more robust to unseen reactive, non-reactive, and long-tail traffic at an equal simulation budget while reaching the goal more often.
\method{} outperforms compute-matched partner diversity and failure-based adversaries, matches or exceeds offline scenario generators that use more compute, and also improves policies with unconstrained dynamics.
Since it creates new interactions while failure replay such as CounterPlay repairs existing ones, combining the two is a promising direction.
More broadly, an adversary need not be rewarded for failures: a dense, attributed signal that is constrained against collisions yields a curriculum of difficult but recoverable interactions.
This approach bridges the gap between simulated self-play and the robust behavior required for real-world deployment.

\section*{Acknowledgement}
This work is part of BrainLinks-BrainTools which is funded by the Federal Ministry of Economics, Science and Arts of Baden-Württemberg within the sustainability program for projects of the excellence initiative II.
This research was funded by the Deutsche Forschungsgemeinschaft (DFG, German Research Foundation) under grant number 539134284, through EFRE (FEIH\_2698644) and the state of Baden-Württemberg. 
\begin{center}
\raisebox{-0.5\height}{\includegraphics[width=0.42\columnwidth]{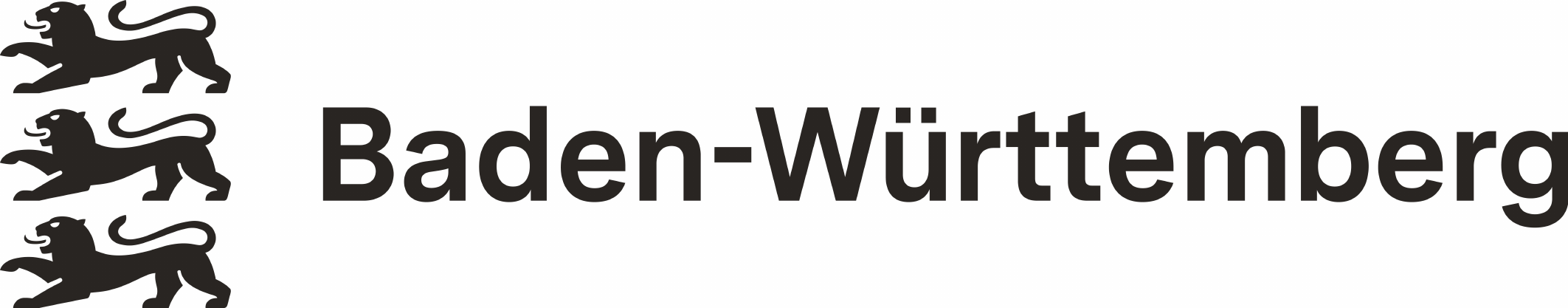}}
\hspace{0.04\columnwidth}
\raisebox{-0.5\height}{\includegraphics[width=0.42\columnwidth]{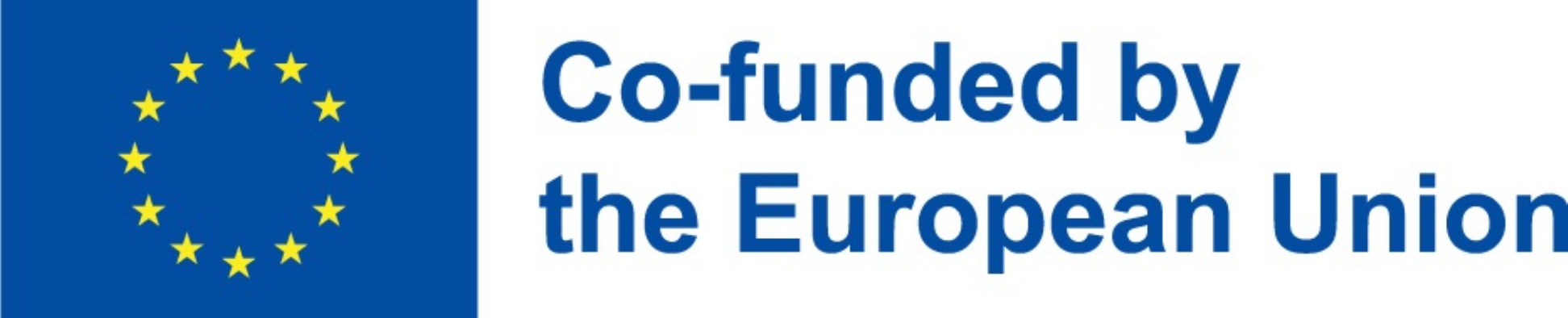}}
\end{center}

{\linespread{0.95}\selectfont
\bibliographystyle{IEEEtran}
\bibliography{references}
}

\end{document}